\documentclass{article}

\usepackage{PRIMEarxiv}

\usepackage[utf8]{inputenc} 
\usepackage[T1]{fontenc}    
\usepackage{hyperref}       
\usepackage{url}            
\usepackage{booktabs}       
\usepackage{amsfonts}       
\usepackage{nicefrac}       
\usepackage{microtype}      
\usepackage{lipsum}
\usepackage{caption}
\usepackage{fancyhdr}       
\usepackage{graphicx}       
\graphicspath{{media/}}     

\title{Latent Diffusion for Large-Scale 3D Neuro-Oncologic MRI Synthesis}

\author{
    \centering
    \begin{minipage}{0.95\textwidth}
    \centering
    \textbf{Austin A. Barr\textsuperscript{1\thanks{Correspondence: Austin A. Barr, austin.barr@ucalgary.ca}}}, 
    \textbf{Anthony J. Winder\textsuperscript{1}}, 
    \textbf{Brij S. Karmur\textsuperscript{2,}\textsuperscript{3}}, 
    \textbf{Sanju Lama\textsuperscript{2,}\textsuperscript{3}}, 
    \textbf{Garnette R. Sutherland\textsuperscript{2,}\textsuperscript{3}}\\[0.75em]
    \textnormal {\textsuperscript{1}Cumming School of Medicine, University of Calgary, Calgary, AB, Canada; 
    \textsuperscript{2}Section of Neurosurgery, Department of Clinical Neurosciences, University of Calgary, Calgary, AB, Canada; \textsuperscript{3}Project neuroArm, Department of Clinical Sciences, University of Calgary, Calgary, AB, Canada}
    \end{minipage}
}

\begin{document}
\maketitle

\begin{abstract}
Limited access to well-curated, large-scale brain magnetic resonance imaging (MRI) data remains a barrier to neuroimaging research. We present two synthetic 3D T1-weighted contrast-enhanced brain MRI datasets derived from publicly available brain metastasis and glioma cohorts. Source images were quality screened, partitioned at the patient level, and standardized to 192 x 192 x 192 voxels at 1-mm isotropic spacing. Independent, dataset-specific latent diffusion pipelines were trained, and full 1,000-step denoising diffusion probabilistic model sampling was used to generate 10,000 synthetic volumes per cohort. Privacy screening involved exact identity testing and pairwise real-synthetic image comparisons, with no evidence of exact or near-exact reproduction of individual training images. This work highlights the potential of synthetic generation to augment available neuro-oncologic imaging data and provides resources for machine-learning development and benchmarking.\\

\end{abstract}

\keywords{Synthetic Data \and Diffusion Models \and Neuroimaging \and Neurosurgery \and Brain Metastasis \and Glioma \and Neuro-Oncology \and Data Sharing}

\section{Introduction}

Machine learning (ML) in neuroimaging is often constrained by limited access to sufficiently large, well-curated imaging datasets \cite{willemink2020preparing}. Although neuroimaging repositories have expanded data availability \cite{markiewicz2021openneuro,clark2013cancer}, open-access resources remain limited, including in neuro-oncology \cite{chan2025publicly}. Patient cohorts are distributed across institutions, often requiring multi-institutional collaboration and complex data-sharing processes to assemble datasets that support robust model training, validation, and generalization \cite{jwa2025can}. Yet, even when such datasets may be assembled, open dissemination remains constrained by patient privacy concerns and institutional data-sharing policies \cite{jwa2025can,johnson2018data}. \\
\\
Increasingly, synthetic data have been positioned as a means of expanding access to and the size of clinical datasets \cite{rajotte2022synthetic,koetzier2024generating}. Synthetic data are artificial records designed to preserve relevant characteristics of real-world data (RWD) without representing direct observations from individual patients \cite{rajotte2022synthetic}. Recent neurosurgical studies have demonstrated encouraging fidelity and utility across both tabular and imaging applications \cite{barr2025synthetic,barr2026synthetic}. Synthetic perioperative records have reproduced key statistical and clinical relationships observed in real-world neuro-oncology data and have supported ML-based prediction of post-operative outcomes \cite{barr2025synthetic}. In imaging, diffusion-generated cervical spine radiographs achieved expert-perceived realism, with neuroradiologists and spine neurosurgeons unable to reliably distinguish synthetic from real images \cite{barr2026synthetic,cspinedataset}. These radiographs also provided useful model initialization for transfer learning, improving landmark localization when external labeled data were limited \cite{barr2026synthetic}. \\
\\
Generating synthetic 3D magnetic resonance imaging (MRI) depicting pathology adds complexity, as anatomical structures and disease features must remain contiguous and spatially consistent across slices and orthogonal imaging planes. The computational demands of generating high-resolution volumetric images further complicate large-scale synthesis. Recent advances in latent diffusion have expanded 3D image synthesis capabilities \cite{wang20253d}, yet large-scale generation of synthetic volumetric datasets from disease-specific imaging populations remains underexplored.  \\
\\
This Data Descriptor presents two collections of synthetic T1-weighted contrast-enhanced (T1CE) brain MRI, generated from independently trained models on brain metastasis \cite{chadha2025yale} and glioma \cite{baid2023brats} cohorts. The primary objectives were to produce large-scale synthetic 3D neuro-oncologic imaging resources and to assess whether the volumes reproduced individual images from the training data. A total of 10,000 synthetic volumes were generated for each cohort. The datasets are provided as resources for neuroimaging research, including machine-learning development, benchmarking, and future studies of synthetic-data utility. \\

\section{Methods}

\subsection{Training data and source selection}

The source data were obtained from The Cancer Imaging Archive (TCIA) \cite{clark2013cancer}. For brain metastases, we used T1CE volumes from the \textit{Yale-Brain-Mets-Longitudinal} collection, version 1 \cite{chadha2025yale}. The images had already undergone brain extraction. We applied cohort-specific eligibility criteria before resampling. Source voxel spacing was required to be $\leq1.0$ mm in the x and y directions and $\leq2.0$ mm in the z direction, limiting the degree of spatial interpolation required during standardization. Images were also required to have a nonzero brain extent of $\leq188$ mm along each axis, providing a small margin to reduce the risk of cropping within the planned 192-mm standardized field of view. \\
\\
For glioma, we used the T1CE Neuroimaging Informatics Technology Initiative (NIfTI) volumes from the segmentation-task training and validation sets of \textit{RSNA-ASNR-MICCAI-BraTS-2021}, version 1 \cite{baid2023brats}. These images were distributed after preprocessing, including brain extraction, registration, and resampling. Accordingly, their 1-mm isotropic spacing was not considered representative of native acquisition resolution, and the Yale source-resolution eligibility thresholds were not applied. Digital Imaging and Communications in Medicine (DICOM) imaging was also available within the collection; however, the correspondence between individual DICOM series and the distributed NIfTI volumes could not be established with sufficient confidence to treat them as independent examinations. To avoid potential duplication, model development was restricted to NIfTI data. \\
\\
Glioma source images were subject to the same 188-mm foreground extent criterion. Given the greater variability in image quality observed in the glioma cohort, an additional manual quality assessment was performed. Images were excluded for severe blur that prevented anatomical interpretation or major motion artifacts. Case-level inclusion and exclusion decisions were recorded before final partitioning.

\subsection{Partitioning and image standardization}

We targeted an 80\% training, 10\% validation, and 10\% test split by patient. For the brain metastasis cohort, we assigned patients to partitions before applying the image eligibility criteria. All eligible examinations from a given patient retained the same assignment. For the glioma cohort, we partitioned eligible subjects after screening in an 80\%/10\%/10\% ratio. Validation data were used for model selection, while test data were held out from model fitting, checkpoint selection, and sampler selection. \\
\\
Selected images were reoriented to right-anterior-superior orientation and centered using the bounding-box center of the nonzero brain foreground. MRI volumes were resampled using cubic interpolation to a 192 x 192 x 192 voxel grid at 1-mm isotropic spacing. Intensities were scaled between the 0.5th and 99.5th percentiles and clipped to [0,1], with the background set to zero. Images were saved as float32 NIfTI volumes and mapped from [0,1] to [$-1$,1] for model training.

\subsection{Generative model training and image generation}

The generative workflow used the 3D MedDiffusion Patch-Volume Autoencoder and BiFlowNet architecture \cite{wang20253d}, with an independent autoencoder and latent diffusion model trained for each dataset. Autoencoder training was performed in two stages: an initial stage using random 64 x 64 x 64 voxel patches, followed by full-volume training on 192 x 192 x 192 voxel images initialized from the selected first-stage checkpoint. Training was performed in intervals followed by review of validation performance to determine whether additional training was warranted. Stage 1 was initially run for 100,000 steps. Validation reconstruction losses and reconstructed validation images were then reviewed, and training was extended when performance continued to improve near the end of the run. Stage 2 was initially run for 50,000 steps and was evaluated using the same approach. \\
\\
For each dataset, the selected autoencoder compressed each MRI into an 8 x 48 x 48 x 48 latent representation, which was used to encode the training and validation images. A separate BiFlowNet latent diffusion model was then trained for each dataset, with 1,000 diffusion timesteps. Candidate diffusion checkpoints were selected based on validation loss and visual review of synthetic images generated using matched sampling seeds. Final synthetic image generation used the full 1,000-step denoising diffusion probabilistic model (DDPM) reverse process \cite{wang20253d,ho2020denoising}. Latent samples produced by this reverse process were decoded by the corresponding autoencoder to obtain full-resolution synthetic MRI volumes. A pilot set of 500 generated volumes was visually reviewed before large-scale sampling.

\subsection{Exact-copy and pairwise similarity assessment}

Exact-copy screening was performed for each dataset by comparing all 10,000 synthetic volumes with the corresponding training images using SHA-256 hashes of both the complete NIfTI files and decoded voxel arrays. \\
\\
A separate pairwise similarity assessment was performed using the 500 pilot synthetic volumes from each dataset. Mean squared error (MSE) and structural similarity index measure (SSIM) were calculated by comparing each pilot synthetic image with every image in the corresponding training set \cite{wang2004image}. As a reference, the same metrics were calculated for every unique pair of training images, and the resulting real-synthetic and real-real distributions were compared using kernel density estimates. The 100 real-synthetic pairs with the highest SSIM were additionally reviewed visually for evidence of reproduction of individual training images.

\subsection{Ethics}

The source datasets used in this study are publicly available and were accessed in accordance with their applicable terms of use and the Creative Commons Attribution 4.0 International (CC BY 4.0) license \cite{chadha2025yale,baid2023brats}. The synthetic images generated in this study were developed for research purposes only. \\

\section{Data Records}

Two synthetic 3D T1CE brain MRI datasets are provided through separate data repositories. The brain metastasis dataset contains 10,000 synthetic volumes generated from a model trained on the \textit{Yale-Brain-Mets-Longitudinal} cohort, and the glioma dataset contains 10,000 synthetic volumes generated from a model trained on the \textit{RSNA-ASNR-MICCAI-BraTS-2021} cohort. Each synthetic image is provided as an individual NIfTI volume with dimensions of 192 x 192 x 192 voxels at 1-mm isotropic spacing. \\
\\
The brain metastasis synthetic dataset is available at  \footnote{\label{fn:metsdataset}https://doi.org/10.18112/openneuro.ds008807.v1.0.0} \cite{openneurometsdataset}, and the glioma synthetic dataset is available at \footnote{\label{fn:gliomadataset}https://doi.org/10.18112/openneuro.ds008811.v1.0.0} \cite{openneurogliomadataset}. 

\section{Data Overview}

\begin{figure}[!h]
  \centering
  \includegraphics[width=\textwidth]{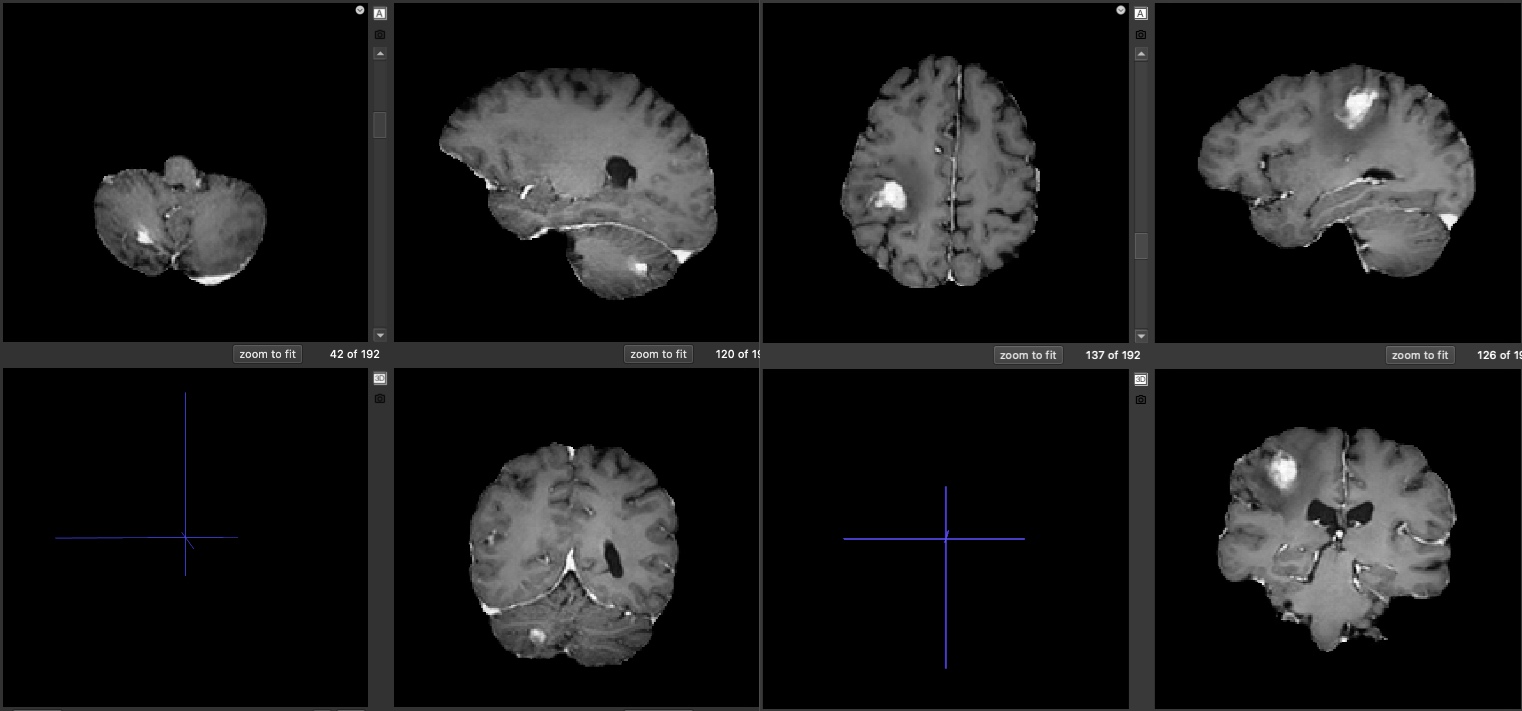}
  \captionsetup{width=\textwidth}
  \caption{Representative synthetic 3D T1CE brain MRI volumes from the brain metastasis dataset. Representative multiplanar views of two synthetic volumes generated from the \textit{Yale-Brain-Mets-Longitudinal}-derived model and captured in ITK-SNAP.}
  \label{fig:figure1}
\end{figure}

\begin{figure}[!h]
  \centering
  \includegraphics[width=\textwidth]{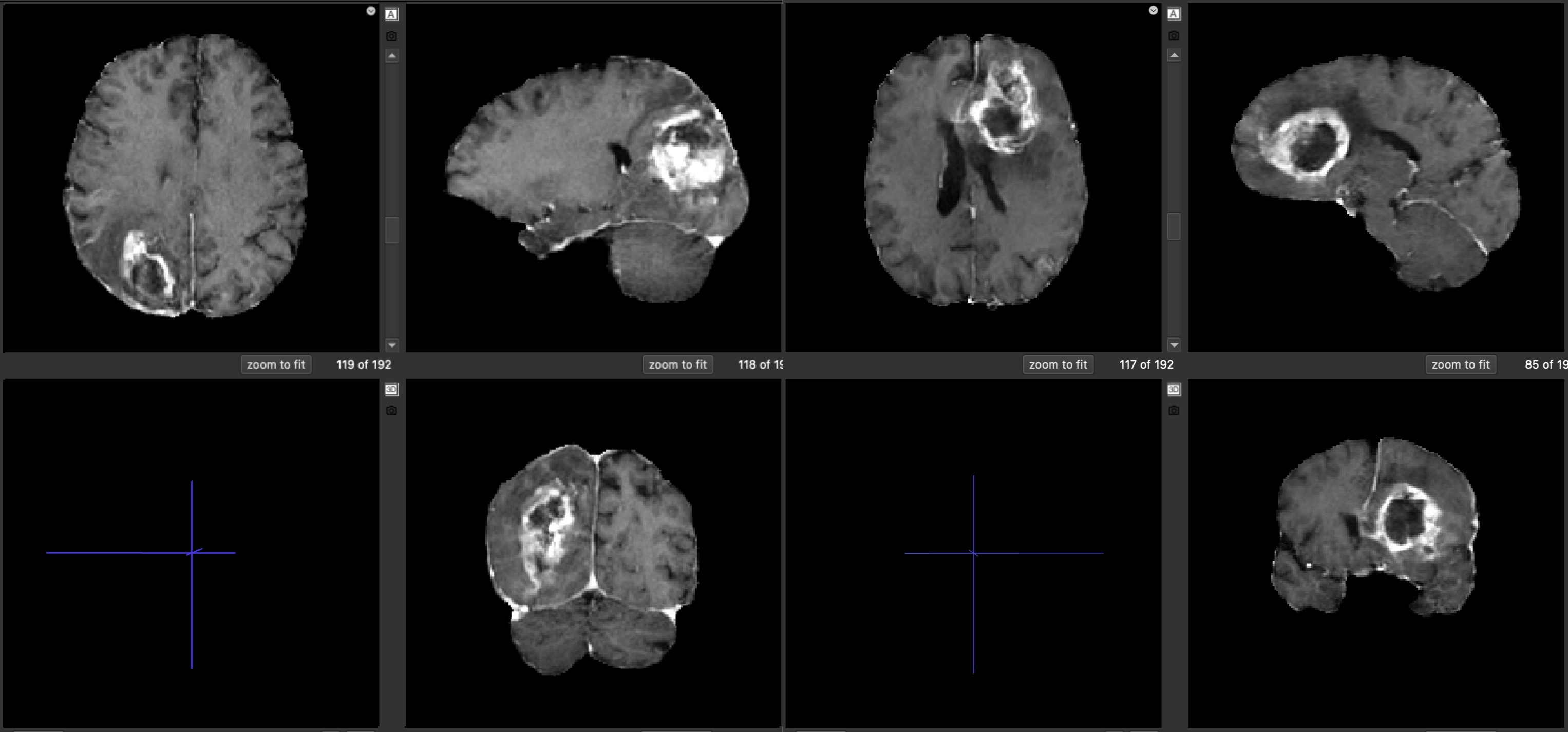}
  \captionsetup{width=\textwidth}
  \caption{Representative synthetic 3D T1CE brain MRI volumes from the glioma dataset. Representative multiplanar views of two synthetic volumes generated from the \textit{RSNA-ASNR-MICCAI-BraTS-2021}-derived model and captured in ITK-SNAP.}
  \label{fig:figure2}
\end{figure}

The final resource comprises two independently generated synthetic 3D T1CE brain MRI datasets, with 10,000 volumes derived from a model trained on the \textit{Yale-Brain-Mets-Longitudinal} cohort and 10,000 volumes derived from a model trained on the \textit{RSNA-ASNR-MICCAI-BraTS-2021} cohort (Table \ref{tab:cohort_composition}). Representative synthetic volumes from each dataset are shown in Figures \ref{fig:figure1} and \ref{fig:figure2}. For the brain metastasis cohort, 1,683 volumes from 792 patients were included in the training set, 254 volumes from 110 patients in the validation set, and 209 volumes from 111 patients in the held-out test set. For the glioma cohort, 912 subjects were included in the training set, 114 in the validation set, and 114 in the held-out test set.

\begin{table}[h]
    \centering
    \captionsetup{width=0.95\textwidth}
    \caption{Source cohort composition and patient-level training, validation, and held-out test partitions used for development of the brain metastasis and glioma generative models.}
    \label{tab:cohort_composition}
    \begin{tabular*}{0.95\textwidth}{@{\extracolsep{\fill}}lcc@{}}
        \toprule
        Characteristic & Brain Metastases & Glioma \\
        \midrule
        Audited real T1CE NIfTI volumes & 8,996 & 1,470 \\
        Final real cohort (volumes / patients) & 2,146 / 1,013 & 1,140 / 1,140 \\
        Training (volumes / patients) & 1,683 / 792 & 912 / 912 \\
        Validation (volumes / patients) & 254 / 110 & 114 / 114 \\
        Held-out test (volumes / patients) & 209 / 111 & 114 / 114 \\
        Synthetic volumes generated & 10,000 & 10,000 \\
        Output matrix and spacing & $192^3$; 1 mm isotropic & $192^3$; 1 mm isotropic \\
        \bottomrule
    \end{tabular*}
\end{table}

\section{Technical Validation}

\subsection{Reconstruction and model selection}

Stage 1 autoencoder training was conducted for 100,000 steps for both datasets. Validation reconstruction losses and reconstructed validation images were then reviewed. Brain metastasis training was extended to 150,000 steps because validation reconstruction performance continued to improve near the end of the initial run, whereas glioma performance had stabilized by 100,000 steps and training was not extended further. \\
\\
Stage 2 autoencoder training was conducted for 50,000 steps for both datasets, after which validation reconstruction losses and reconstructed validation images were reviewed. The selected Stage 2 checkpoints were step 37,026 for the brain metastasis model and step 13,680 for the glioma model. \\
\\
Both BiFlowNet diffusion models were trained for 200,000 steps. Final checkpoint selection incorporated validation loss and visual comparison of synthetic images generated with matched sampling seeds. The selected exponential moving average (EMA) checkpoints were the 200,000-step checkpoint for the brain metastasis model and the 120,000-step checkpoint for the glioma model. 

\subsection{Exact identity and similarity-based memorization screening}

\begin{figure}[!h]
  \centering
  \includegraphics[width=\textwidth]{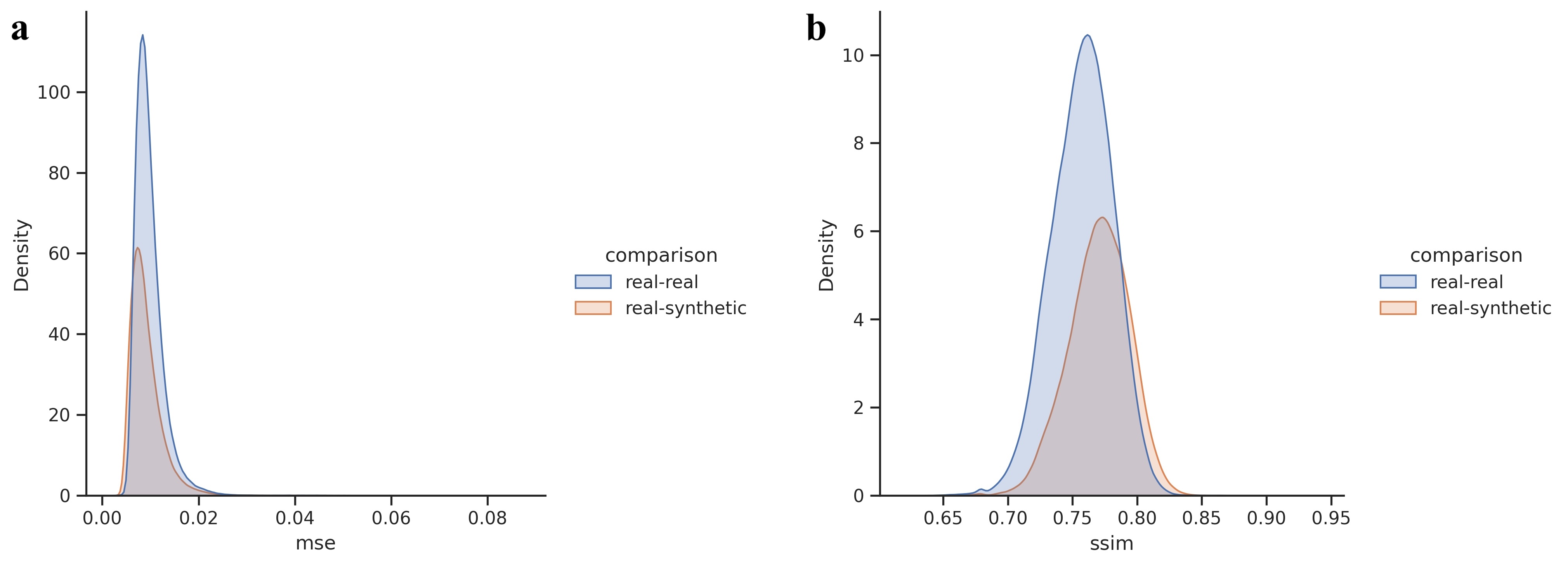}
  \captionsetup{width=\textwidth}
  \caption{Pairwise image similarity in the brain metastasis analysis. Panel (a) shows mean-squared error (MSE); panel (b) shows structural similarity index measure (SSIM). Blue curves represent unique real-real pairs and orange curves represent real-synthetic pairs. Lower MSE and higher SSIM indicate greater similarity in the evaluated image representation.}
  \label{fig:figure3}
\end{figure}

\begin{figure}[!h]
  \centering
  \includegraphics[width=\textwidth]{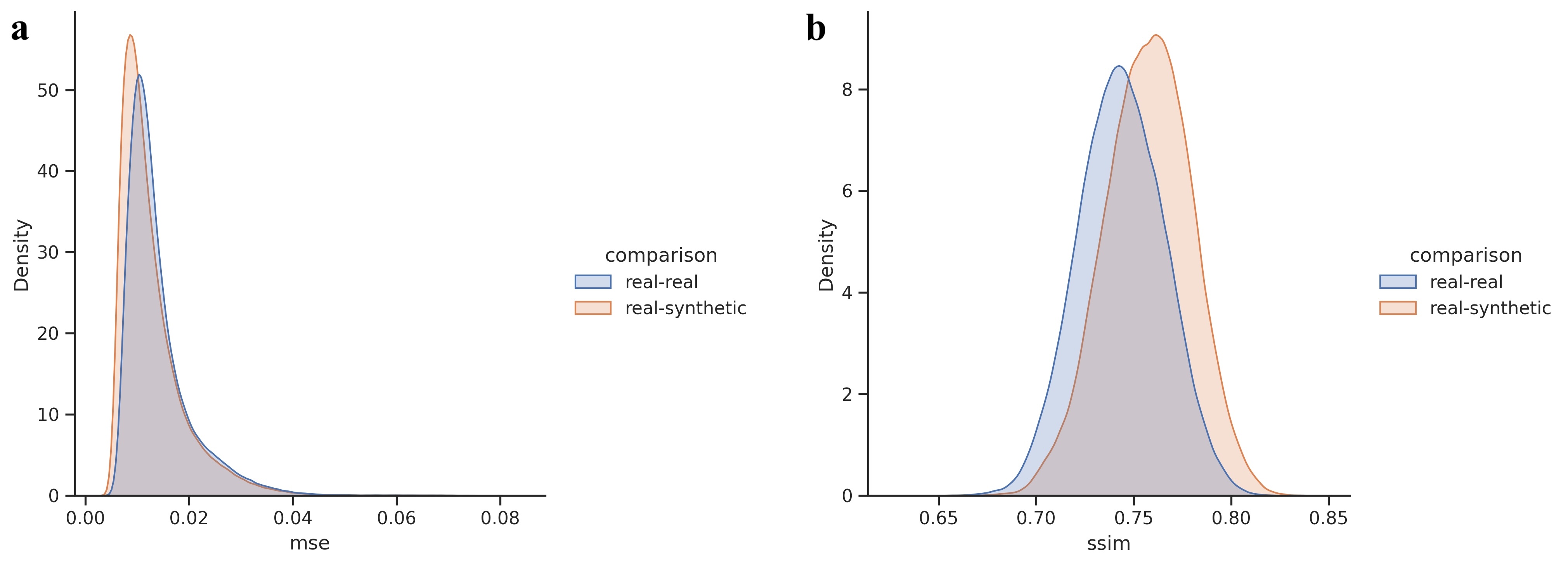}
  \captionsetup{width=\textwidth}
  \caption{Pairwise image similarity in the glioma analysis. Panel (a) shows mean-squared error (MSE); panel (b) shows structural similarity index measure (SSIM). Blue curves represent unique training-training pairs and orange curves represent training-synthetic pairs. Lower MSE and higher SSIM indicate greater similarity in the evaluated image representation.}
  \label{fig:figure4}
\end{figure}

Across the two 10,000-volume releases, there were zero exact complete-file SHA-256 matches and zero exact decoded-voxel-array matches against the 1,683 brain metastasis training images and 912 glioma training images. \\
\\
Similarity-based screening was performed separately using the 500 pilot synthetic volumes generated for each dataset. MSE and SSIM were calculated by comparing each pilot synthetic image with every image in the corresponding training set. The same metrics were calculated for every unique pair of training images to provide a real-real reference distribution. Kernel density plots of the resulting distributions are shown for the brain metastasis and glioma datasets in Figures \ref{fig:figure3} and \ref{fig:figure4}, respectively. The real-synthetic and real-real distributions demonstrated substantial overlap, consistent with the synthetic images sharing the overall structural characteristics present in the training data. However, the distributions remained well separated from the theoretical limits of MSE = 0 and SSIM = 1 and showed no distinct concentration of real-synthetic pairs at these extremes to suggest reproduction of individual training images. \\

For each dataset, the 100 training-synthetic pairs with the highest SSIM were reviewed visually. No visually apparent reproduction of an individual training image was identified among these pairs.

\section{Usage Notes}

\subsection{Intended uses}

The synthetic datasets are intended as research resources for computational neuroimaging and machine-learning development. Potential applications include method development, model pretraining, benchmarking, data-augmentation studies, and investigation in settings where neuro-oncologic imaging datasets are limited. The images should be treated as synthetic research data and not as substitutes for RWD. 

\subsection{Limitations}

Several limitations should be considered. The brain metastasis and glioma designations identify the source cohorts used to train the respective generative models and do not guarantee that every generated volume contains visible tumor. The prevalence, morphology, location, and imaging characteristics of pathology in the synthetic datasets have not been formally quantified relative to source cohorts. The synthetic volumes have not undergone expert validation by neuroradiologists or neurosurgeons. Furthermore, although exact-identity and similarity-based screening found no evidence of reproduction of individual training images within the analyses performed, these evaluations do not establish the complete absence of privacy risk. \\
\\
These datasets were developed for research use and should not be used for clinical diagnosis, treatment planning, prognostication, or other patient-care decisions.

\subsection{Future research and validation}

Prior synthetic-data work has demonstrated substantial fidelity and utility across both tabular and imaging applications \cite{barr2025synthetic,barr2026synthetic,barr2025large}. Similar evaluations provide several directions for further study of the present 3D MRI datasets. Blinded assessment by neuroradiologists and neurosurgeons could evaluate anatomical and pathological realism, and the ability of reviewers to distinguish synthetic from real MRI. Quantitative studies could further characterize whether tumor frequency, morphology, spatial distribution, and other clinically relevant imaging features are preserved. Downstream utility could be evaluated by using the synthetic volumes for model pretraining or data augmentation and assessing performance on independent real-world datasets, particularly in low-data settings. Where appropriate annotations are available or subsequently generated, tasks such as tumor segmentation, classification, and other neuro-oncologic imaging applications could provide additional measures of synthetic-data utility. These evaluations would complement the technical and memorization-focused validation reported here and more directly establish the potential role of the datasets in neuroimaging research. \\

\section{Funding}

This work was supported by the Lambda AI Research Program Grant as well as the Mach-Gaensslen Foundation.

\newpage

\bibliographystyle{unsrt}  
\bibliography{references}


\end{document}